\documentclass[10pt, a4paper]{article}
\usepackage[final]{lrec2026} 
\usepackage{float}
\usepackage{amsmath}
\usepackage{tabularx}
\usepackage{array}
\usepackage{appendix}

\title{Combining Linguistic Priors and Semantic Constraints for Low-Resource Swahili Speech Recognition}

\name{Hyunjoo Cho$^{1^*}$, Younghee Jeong$^{2^*}$, Mohamed Khattab$^{3^*}$, Adrianna Paszkowska$^{2^*}$}

\address{ 
        $^1$ Independent Researcher, South Korea; 
        $^2$ University of Tübingen, Germany; $^3$ Independent Researcher, Qatar   \\
        {\small * These authors contributed equally to this work. Names ordered alphabetically.\vspace{0.5em}} \\
        annettehjc@gmail.com, younghee.jeong@student.uni-tuebingen.de \\
        khattab005944@gmail.com, adrianna.paszkowska@student.uni-tuebingen.de
        \vspace{1em}}

\abstract{
Low-resource Automatic Speech Recognition (ASR) remains a significant challenge due to the limited availability of annotated speech data and high acoustic variability. In this study, we fine-tune a pre-trained multilingual XLSR-53 model on Swahili Mozilla Common Voice. On continuous read speech (Swahili Bible), decoding with a 5-gram KenLM language model as a linguistic prior reduces Word Error Rate (WER) by 34\% relative to greedy decoding (31.79\% to 20.98\%). The same language model degrades performance on noisy, isolated digit utterances, where mapping hypotheses to the closed digit vocabulary is more effective: Levenshtein matching reaches 20.20\% WER, while a multilingual MiniLM embedding mapping reaches 44.37\%. We also report an exploratory LoRA experiment on a smaller wav2vec 2.0 Base model (54.29\% vs. 24.53\% WER for full fine-tuning), where the change of backbone confounds the comparison. We present this work as an empirical case study of decoding strategies in low-resource ASR rather than a unified end-to-end architecture.
 \\ \newline  }

\begin{document}

\maketitleabstract

\section{Introduction}
\subsection{Automatic Speech Recognition on Low-Resourced Languages}
Automatic Speech Recognition (ASR) has achieved substantial progress in recent years, largely due to breakthroughs in deep learning, as well as the availability of large, labelled datasets for multiple high-resource languages such as English and French. However, many low-resource languages remain under-represented in ASR research due to the imbalance between the significant effort required to collect and annotate speech data and the perceived technological or commercial return on investment. This lack of data has created a void in the digital representation of these languages, further entrenching disparities in access to language technologies critical for education, governance, and social inclusion. As a result, despite the potential of ASR technologies to support language documentation and preservation, development efforts for these languages remain limited.

Many languages, such as Swahili, are still classified as low-resource due to insufficient annotated corpora \citep{shikali2020enhancing}. Although Swahili is spoken by millions across East Africa and serves as a lingua franca in several countries \citep{amidu1995kiswahili}, the amount of publicly available standardised speech data remains relatively small compared to high-resource languages. This motivated our project, as Swahili represents a prime example of a language that is widely spoken and socially significant, yet remains under-represented in ASR development. 


\subsection{Swahili}
Swahili, also known as Kiswahili, is a Bantu language spoken by around 100 million people in Africa \citep{swahiliLanguage} and used mainly in Tanzania and Kenya \citep{worldKiswahiliLangDay}. 

Swahili serves official and institutional functions across several East African countries\footnote{\citet{factsAboutSwahili}, \textit{`A Guide to Swahili - 10 Facts about Swahili language'}, Accessed February 11, 2026.}. In Tanzania, Swahili often functions as a lingua franca and as the language of administration and primary education \citep{ekwelie1971swahili}. In Kenya, Swahili operates as the second main language, used in administration and primary education \citep{harries1976nationalization}. Similarly, Congo and Uganda also recognise Swahili as a part of the administrative languages\footnote{\citet{swahiliBaylorUni}, \textit{`Modern Languages and Cultures: Swahili'}, Accessed February 14, 2026.}.

Centuries of trade with Arabian merchants along the east coast of Africa heavily shaped Swahili's vocabulary \citep{baldi2012arabic}. Consequently, a substantial portion of its loanwords originates from Arabic due to this profound historical influence, followed by English, Portuguese, and German \citep{loadWords, baldi2012arabic, schadeberg2009loanwords}.


\section{Related Work}
\subsection{Phonological Factors in Multilingual ASR}
Prior work in multilingual and cross-lingual ASR has shown that the phonological similarity between pre-training and target languages substantially influences recognition performance \citep{melnarliu2006combined}. Models pre-trained on high-resource languages tend to generalise more effectively to languages with overlapping phoneme inventories, while typologically distinct sounds often result in systematic substitution errors \citep{melnarliu2006combined}.

This is particularly relevant for Swahili, which contains a simple five-vowel system with a comparatively rich inventory of 33 consonants. These consonants include prenasalised stops and fricatives (e.g., \texttt{dh}, \texttt{gh}, \texttt{ng’}) and segments such as \texttt{sh} and \texttt{gw} \citep{continiMorava, swahiliLanguageHandbook}. Previous studies suggest that when such phonemes are under-represented in multilingual pre-training data, they are frequently replaced by acoustically similar segments, limiting the effectiveness of cross-lingual transfer in low-resource settings \citep{swahiliadjverbs, swahiliLanguageHandbook}.

\subsection{Low-resource ASR training on Mvskoke}
\label{subsec:mvskoke}
Swahili is not the only low-resource language for which ASR systems have been developed. Recent studies have explored ASR training strategies for various under-resourced languages. For instance, \citet{mvskoke} investigate ASR for the Mvskoke language by fine-tuning adapter modules and evaluating their effectiveness within large multilingual pre-trained models \citep{mvskoke}.
They used Meta's Massively Multilingual Speech model (MMS) \citep{pratap2023scalingspeechtechnology1000} and XLSR-53 \citep{mvskoke}. For MMS, they used two variants: MMS-1B-L1107 (1 billion parameters) as the primary base model, and MMS-300M (300 million parameters) for comparison with XLSR-53 \citep{mvskoke}. MMS would be expected to outperform XLSR-53, since MMS was trained on a substantially broader set of languages, whereas XLSR-53 was pre-trained on a comparatively smaller set of higher-resource multilingual settings \citep{arabicAsr, largedatatraining}. 

However, prior work suggests that ASR performance in very low-resource settings does not depend solely on model scale or multilingual coverage, but also on factors such as data quality, linguistic similarity, and training pipelines \citep{mvskoke}.

\subsection{Model Selection: Wav2Vec 2.0}
This study employs the Wav2Vec 2.0 model \citep{wav2vec2}, a self-supervised multilingual speech representation model, for several reasons. Its pre-training paradigm learns acoustic structure directly from raw waveform data before any exposure to transcriptions. Consequently, when fine-tuned on a target language, the model is particularly effective at mapping acoustic features to phonemic units, even with limited labelled data \citep{wav2vec2}. 
In the case of Swahili, this allows us to evaluate how effectively the model can learn the sound-to-phoneme mapping specific to Swahili's phonological system, utilising the acoustic representations acquired during self-supervised pre-training.

Wav2Vec 2.0 also offers a modular pipeline in which the acoustic model and the language model operate as separable components, enabling interpretability and modular analysis. By default, the model performs greedy decoding based solely on acoustic predictions. Beyond this, external components can then be incrementally added to the decoding pipeline. Such analysis provides deeper insight into where the primary challenges of Swahili ASR lie—whether in acoustic modelling, language modelling, or both.

The XLSR-53 model is relatively compact. While model size alone does not determine deployment feasibility, the smaller footprint of XLSR-53 makes it a more viable candidate for future integration into resource-constrained environments such as mobile devices or embedded systems. 

\subsection{Self-Supervised Multilingual Models and Efficient Adaptation}

The multilingual pre-training of these architectures makes them particularly suited for low-resource settings, as the model can transfer acoustic knowledge from higher-resource languages to the target language. Recent advances in low-resource ASR increasingly rely on self-supervised acoustic models such as Wav2vec 2.0 \citep{wav2vec2}, including its cross-lingual extensions XLSR-53\citep{conneau2021xlsr} and XLS-R\citep{xlsr}, as well as Meta’s Massively Multilingual Speech (MMS) \citep{pratap2023scalingspeechtechnology1000}. These models serve as strong baselines for low-resource adaptation, as fine-tuning pre-trained speech representations significantly improves recognition accuracy under limited transcribed data \citep{wav2vec2, xlsr, pratap2023scalingspeechtechnology1000}. 
 
However, the Mvskoke study by \citet{mvskoke} (Section~\ref{subsec:mvskoke}) found that broader multilingual coverage does not consistently yield better performance: in their experiments, XLSR-53 outperformed the similarly sized MMS-300M when little training data was available, although MMS-300M overtook it with about four hours of data. They also found that training only a small adapter on the 1B-parameter MMS model gave the best accuracy, which motivates parameter-efficient adaptation. Parameter-efficient tuning methods, including adapters and Low-Rank Adaptation (LoRA), update only a subset of model parameters, reducing computational and storage requirements while enabling scalable multilingual deployment \citep{lora}. Although such approaches facilitate rapid experimentation, they may limit full model adaptation compared to updating all parameters.

Beyond model adaptation, decoding strategies also play a critical role in robustness. Hybrid CTC decoding with n-gram language models such as KenLM improves grammatical fluency in continuous speech \citep{ctc, heafield-2011-kenlm}, while sentence embeddings \citep{reimers-gurevych-2019-sentence} offer a possible way to map noisy hypotheses onto a closed vocabulary, which we examine in Section~\ref{subsec:domain-matching}. 

\section{Methodology}
\label{sec:methodology}
\subsection{Overview} 
The inherent challenge in low-resource environments lies in the acoustic and contextual disparity between diverse datasets. Standard CTC-based greedy decoding, which selects the token with the highest probability at each time step, serves as a common baseline \citep{wav2vec2}.

In addition to this baseline, we integrate an external n-gram language model into the CTC decoding pipeline, targeting the agglutinative morphology of Swahili. 
This modular decoding approach preserves the acoustic backbone unchanged and adds linguistic constraints only at the decoding stage. Unlike recent trends that rely on Large Language Models (LLMs) for ASR error correction—which can introduce hallucinations in low-resource settings \citep{fang2025fewerhallucinationsverificationthreestage} or require significant computational overhead \citep{ma2023generativelargelanguagemodels}—our approach emphasises stability and resource efficiency. 



\subsection{Linguistic Prior Integration via KenLM}
This approach focuses on rectifying transcriptions in continuous speech by incorporating an external N-gram language model as a linguistic prior. While the acoustic backbone generates frame-level character posterior probabilities, the raw outputs are highly susceptible to word segmentation errors and improper token splitting due to Swahili's complex, agglutinative morphological structure. To mitigate these character-to-word transition errors, we employ a 5-gram\footnote{We adopt the 5-gram language model originally provided by \citetlanguageresource{N-gram} via the Hugging Face Model Hub.} KenLM \citep{heafield-2011-kenlm} to effectively model the transition probabilities of canonical Swahili word sequences and suppress structurally unviable word splits.

During inference, a beam search decoder integrates the acoustic frame scores with the language model constraints using the following joint scoring function: 
\[ \text{Score}(Y) = \log P_{\mathrm{am}}(Y|X) + \alpha \log P_{\mathrm{lm}}(Y) + \beta |Y| \]

where $P_{\mathrm{am}}(Y|X)$ and $P_{\mathrm{lm}}(Y)$ denote the probabilities generated by the acoustic model and the N-gram language model, respectively. The parameters $\alpha$ and $\beta$ represent the language model weight and word insertion penalty, respectively, while $X$ and $Y$ signify the input acoustic signal and the candidate transcription hypothesis. This mechanism ensures that the final decoded string strictly aligns with the syntactic boundaries and lexical patterns of standard Swahili, effectively lowering Word Error Rates (WER) in sentence-level evaluation.

In our implementation, the decoding was performed using the pyctcdecode library. Following the default configurations optimized for standard CTC decoding pipelines, these parameters were set to $\alpha = 0.5$ and $\beta = 1.5$.

\subsection{Evaluation Metrics}

\subsubsection{Word Error Rate}
Word Error Rate is the standard performance metric in ASR evaluation, defined by the minimum number of insertions, deletions, and substitutions required to transform the hypothesis into the reference string. 
\[
\mathrm{WER} = \frac{S_{\text{word}} + D_{\text{word}} + I_{\text{word}}}{N_{\text{word}}}
\]
In this equation, $S_{\text{word}}$, $D_{\text{word}}$, and $I_{\text{word}}$ denote the number of word-level substitutions, deletions, and insertions, respectively. $N_{\text{word}}$ represents the total number of words in the reference transcript. This metric captures the overall accuracy of the transcription at the linguistic unit level \citep{WER}.

However, as noted by \citet{WER}, while WER is a crucial indicator, its correlation with complex linguistic factors can vary depending on the task domain. 

\subsubsection{Character Error Rate}
In this study, we also report Character Error Rate (CER) alongside WER on the continuous read-speech evaluation. 
WER measures errors at the word level and is highly sensitive to Swahili's agglutinative morphology. As a result, even minor variations in prefixes or suffixes can cause an entire word to be counted as incorrect. In contrast, CER captures errors at the character level, providing a more fine-grained assessment of phonetic recognition accuracy. 
\[
\mathrm{CER}=\frac{S_{\text{character}} + D_{\text{character}} + I_{\text{character}}}{N_{\text{character}}}
\]
Here, $S_{\text{character}}$, $D_{\text{character}}$, and $I_{\text{character}}$ refer to the count of character-level substitutions, deletions, and insertions, respectively. $N_{\text{character}}$ indicates the total number of characters in the ground-truth reference. 
CER is reported only for the continuous read-speech evaluation, as character-level granularity becomes uninformative on the single-word digit utterances used in Section~\ref{subsec:domain-matching}, where word-level errors dominate.
\subsection{Dataset}
\subsubsection{CommonVoice}
In this project, we used a Swahili dataset from Mozilla Common Voice \citeplanguageresource{commonVoiceData} to fine-tune an automatic speech recognition (ASR) model based on XLSR-53 \citep{wav2vec2}. The Common Voice corpus is an open-source dataset created by volunteers from around the world, which has enabled the creation of diverse and representative speech data for numerous languages. The specific version used in our work was Common Voice 9.0 Release, dated 2022-04-27 \citeplanguageresource{deltaRelease}, which includes recorded clips in addition to human-validated transcriptions, making it suitable for our task.

Before training our model, we performed multiple pre-processing steps in order to improve data quality. First, we extracted only the necessary components, such as the transcriptions, audio paths, and clips; unnecessary files, such as text scripts and invalidated data, were excluded to optimise storage space and processing time. We also utilised \textit{Pydub 0.25.1 } to clean and standardise the clips by splitting on silence using the \texttt{split\_on\_silence} function with a threshold of -40 dB and a minimum silence length of 150 ms. In addition, we discarded clips shorter than 200 ms and converted all audio files to WAV format with a 16 kHz sampling rate and mono channel. This ensures that our settings align with the input requirements of our model and reduces inconsistencies caused by noise or recording quality.

We fine-tuned the XLSR-53 model using 138 hours (120,100 utterances) from the Common Voice Swahili corpus \citeplanguageresource{deltaRelease}. To maximise the available training data in this low-resource setting, we adopted a 90/10 training/evaluation split, using 108,090 samples for training and retaining 12,010 samples for evaluation. We applied a fixed hyperparameter configuration for a single epoch without iterative tuning or checkpoint selection; hence, the evaluation set functions strictly as an unseen, in-domain test set. Under greedy decoding, the baseline model achieved a WER of 24.53\% on this evaluation split.

While this baseline establishes performance on in-domain Swahili speech, we further evaluate the model on two out-of-domain datasets. The main evaluation of KenLM-based decoding uses the Swahili Bible continuous read-speech dataset~\citeplanguageresource{kiswahilitts}, which allows us to assess the contribution of linguistic priors under clean acoustic conditions. The noisy Spoken Swahili Digit Dataset (SSDD)~\citeplanguageresource{regak} is used only in the exploratory experiments on isolated utterances and is described in Section~\ref{subsec:SSDD}.


\subsubsection{MendeleyData: Swahili Bible}
\label{subsec:TTS}
For evaluation, the Kiswahili audio Bible from Mendeley Data was employed \citeplanguageresource{kiswahilitts}. Crucially, while this dataset was originally recorded to serve as a foundational corpus for training Text-to-Speech systems, it consists entirely of natural, high-quality human read-speech rather than synthetically generated audio.
\begin{table}[H]
\centering
\begin{tabular}{l l}
\hline
\textbf{Feature} & \textbf{Value} \\
\hline
Source & Mendeley \\
Description & Swahili Bible (Read-Speech)\\
Domain & Continuous Speech\\
Total Samples & 6,156 \\
Sampling Rate & 22.05 kHz \\
Avg. Duration & $\sim$3.5 sec \\
Total Duration & $\sim$6.0 hours \\
Speakers & Single (Clean) \\
\hline
\end{tabular}
\caption{Statistics of the Kiswahili human read-speech dataset used for continuous speech evaluation}
\label{tab:tts_stats}
\end{table}

We explicitly motivated this design choice to establish an acoustic upper-bound for our KenLM-based decoding approach. By utilizing clean, single-speaker continuous utterances, we can isolate and rigorously evaluate the KenLM language model's capacity to resolve complex Swahili agglutinative morphology and word segmentation errors, independent of background acoustic degradation.

Each file has a duration ranging from 1 to 12.5 seconds and was recorded in a controlled environment \citeplanguageresource{kiswahilitts}; therefore, the recordings are clean and of high quality. All recordings were saved as a single-channel audio with a sampling rate of 22.05 kHz.
To ensure compatibility with the Wav2Vec 2.0 architecture, all audio samples were resampled to 16 kHz and converted to a single-channel.

The external 5-gram KenLM \cite{heafield-2011-kenlm} used during decoding was obtained from a third-party repository whose training corpus is not fully documented. We inspected the recovered vocabulary and n-grams from the distributed binary. The extracted text appears to consist predominantly of newswire and general-domain written Kiswahili rather than biblical text. Nevertheless, some degree of linguistic domain overlap cannot be ruled out because both corpora represent formal written Kiswahili.


\subsection{Models}
\label{subsec:models}
Our system consists of two primary components: an acoustic backbone and an external n-gram language model. We utilise XLSR-53 as the core acoustic model to extract speech features from the Swahili audio data, and integrate a 5-gram KenLM language model at the decoding stage via beam search. The embedding-based vocabulary matching for isolated utterances is explored separately in Section~\ref{subsec:domain-matching}.
\subsubsection{Acoustic Model: Wav2Vec 2.0 Large XLSR-53}
For the acoustic backbone, we utilise Wav2Vec 2.0 Large XLSR-53 \citep{wav2vec2}, a cross-lingual variant pre-trained on 53 languages. 
The model is built on three main components: a convolutional neural network (CNN) feature encoder that extracts latent speech representations, a quantisation module that discretises these features, and a Transformer network that learns contextualised embeddings over the entire sequence \citep{wav2vec2}. During pre-training, spans of the latent representations are masked (approximately 49\% of all time steps), and the model is trained to identify the correct quantised target among a set of distractors through a contrastive loss, supplemented by a diversity loss that encourages uniform utilisation of codebook entries \citep{wav2vec2}. 
This joint learning of discrete speech units and contextualised representations substantially outperforms two-step pipelines that learn quantised units separately. Moreover, the model achieves remarkable performance even in ultra-low-resource scenarios. Table~\ref{tab:wav2vec2_config} shows the configuration of the model.


For fine-tuning on Swahili, a randomly initialised linear projection layer was added on top of the pre-trained Transformer outputs, mapping the hidden dimension (1,024) to the target vocabulary size. The model was optimised using Connectionist Temporal Classification (CTC) loss \citep{ctc}, which enables sequence-level alignment between predicted character sequences and ground-truth transcriptions without requiring explicit frame-level annotation. 
We used an \textit{AdamW} optimiser with a learning rate of $1 \times 10^{-4}$ and a batch size of 8. The model was trained for 13,512 steps and a linear warm-up of 1,000 steps for the learning rate schedule.

\begin{table}[H]
\centering
\begin{tabular}{l c}
\hline
\textbf{Parameter} & \textbf{Configuration} \\
\hline
Layers & 24 \\
Hidden size & 1024 \\
FFN size & 4096 \\
Attention heads & 16 \\
Parameters & $\sim$317M \\
Epoch & 1 \\
Training Steps & 13,512 \\
Batch size & 8 \\
Optimizer & AdamW \\
Learning Rate & $1 \times 10^{-4}$ \\
Loss Function & CTC loss \\

\hline
\end{tabular}
\caption{XLSR-53 fine-tuning configuration}
\label{tab:wav2vec2_config}
\end{table}

The feature encoder was kept frozen throughout fine-tuning, while the Transformer parameters were updated after an initial warm-up phase in which only the output classifier was trained. A SpecAugment-style masking strategy was applied to the encoder outputs during fine-tuning to mitigate overfitting — a challenge particularly critical in low-resource settings such as Swahili where labelled training data remains scarce. 

\subsubsection{N-gram LM: KenLM}
To implement the language model-based decoding, we utilised a pre-trained Swahili 5-gram language model sourced from the Adeptschneider repository \citeplanguageresource{N-gram} on the Hugging Face Model Hub. This language model was integrated into our framework using the KenLM library to perform efficient beam search decoding \citep{heafield-2011-kenlm}. According to its model card, the language model was built from Mozilla Common Voice 12.0 Swahili text; however, the exact corpus composition and preprocessing are not documented by the original authors. We therefore use it as provided and note this as a reproducibility caveat.




\section{Results}
\subsection{Overall Performance Comparison}

\begin{table}[!ht]
\centering
\small
\renewcommand{\arraystretch}{1.3}
\begin{tabularx}{\columnwidth}{|l|X|X|}
      \hline
      \textbf{Method} & \textbf{WER(\%)} & \textbf{CER(\%)} \\ \hline
      Greedy (Baseline) & 31.79 & 9.22 \\ \hline
      \textbf{KenLM Beam Search} & \textbf{20.98} & \textbf{4.89} \\ \hline
\end{tabularx}
\caption{Performance comparison on continuous Swahili Bible read-speech dataset}
\label{tab:tts_results}
\end{table}

As summarised in Table~\ref{tab:tts_results}, integrating the KenLM language model substantially improves recognition of continuous read speech. Compared with greedy decoding, KenLM beam search reduced the WER from 31.79\% to 20.98\%, a 34.00\% relative reduction, and the CER from 9.22\% to 4.89\%. Results on noisy, isolated utterances are reported separately in Section~\ref{subsec:domain-matching}.

As an additional reference for the broader Swahili ASR landscape, \citet{sharma2025whisper} report a WER of 30.62\% when fine-tuning Whisper Tiny on the KenSpeech Swahili corpus ($\sim$19.7h, 100 epochs). We cite this as an indicative reference point rather than a controlled comparison, since the training corpus, data volume, and model architecture differ from our setup. Although the experimental settings are not directly comparable, both studies report error rates in a similar range, suggesting that Swahili ASR remains a challenging task under current low-resource conditions.

\section{Exploratory Experiments}
\label{sec:exploratory}

Beyond the main contribution of KenLM-based linguistic prior integration (Section~3),
we conducted two additional lines of investigation. First, we explored domain-vocabulary matching strategies for isolated utterances, where n-gram language models are inapplicable due to the absence of sequential context. Second, we examined parameter-efficient adaptation via Low-Rank Adaptation (LoRA) as a computationally cheaper alternative to full fine-tuning.

We report both sets of results to illustrate the practical trade-offs between decoding complexity, adaptation cost, and recognition accuracy in low-resource ASR.

\subsection{Domain-Vocabulary Matching for Isolated Utterances}
\label{subsec:domain-matching}

The KenLM language model relies on n-gram transition probabilities estimated from continuous text, making it ineffective for isolated, single-word utterances where no surrounding context exists. On the SSDD dataset, KenLM-augmented beam search degraded performance relative to greedy decoding (WER 76.00\% vs.\ 73.77\%), as the language model favoured high-frequency corpus words over acoustically plausible digit candidates.

To address this limitation, we explored two alternative strategies for mapping noisy ASR hypotheses to a closed domain vocabulary (Swahili digits 0--9): a semantic embedding approach and a Levenshtein-distance baseline.

\subsubsection{Dataset}
\label{subsec:SSDD}
To evaluate domain-vocabulary matching on noisy, isolated utterances, we use the Spoken Swahili Digit Dataset (SSDD)\footnote{\citetlanguageresource{regak}, \textit{regak/Spoken-swahili-Digit-Dataset}, Accessed February 12, 2026.}, first published on 22 October 2021. The dataset consists of isolated utterances recorded in diverse speaker environments \citep{SwahiliSpeechDatasetDevelopment}; 
each speaker read the digits 0 to 9 in ten distinct tonal variations, resulting in 100 recordings per speaker and a total of 3,000 recordings (Table~\ref{tab:ssdd_stats}).   

\begin{table}[H]
\centering
\begin{tabular}{l l}
\hline
\textbf{Feature} & \textbf{Value} \\
\hline
Source & GitHub \\
Domain & Isolated Digits (0-9) \\
Total Samples & 3,000 \\
Sampling Rate & 8 kHz \\
Avg. Duration & $\sim$0.74 sec \\
Total Duration & $\sim$37 minutes \\
Speakers & 30 (11 female, 19 male) \\
\hline
\end{tabular}
\caption{Statistics of the SSDD used for the isolated-utterance experiments. Note the low sampling rate and short duration.}
\label{tab:ssdd_stats}
\end{table}
The recordings were collected from speakers across eight different neighbourhoods in Tanzania in various office environments, which introduces diverse background noise. Each file has a fixed length of 0.74 seconds.

During pre-processing, all audio files were upsampled from 8 kHz to 16 kHz to match the input requirements of the model. However, the resampling does not recover spectral content beyond the original 4 kHz limit; this bandwidth mismatch is further discussed in Section~\ref{challenges}.

\subsubsection{Semantic Embedding Approach}
\label{subsubsec:semantic-embedding}

A post-processing mechanism was implemented to project ASR hypotheses into a shared semantic vector space using a multilingual Sentence Transformer. Specifically, \texttt{paraphrase-multilingual-MiniLM-L12-v2} \citep{reimers-gurevych-2019-sentence, wang2020minilmdeepselfattentiondistillation} was used to compute embeddings for both the greedy decoding output and each entry in the predefined digit vocabulary.

For a given ASR hypothesis $h$, the system retrieves the most similar entry $w^*$ from the domain vocabulary $V$ by maximising cosine similarity:
$$
w^* = \arg\max_{w \in V} \frac{E(h) \cdot E(w)}{\|E(h)\| \|E(w)\|}
$$
where $E$ denotes the sentence embedding function.

A multilingual transformer was chosen over Swahili-specific monolingual models because monolingual models enforce strict dictionary matches that reject corrupted ASR outputs as out-of-vocabulary errors. In principle, the multilingual embedding space provides continuous vector
representations that can tolerate minor orthographic variations (e.g., mapping \textit{shifuri} to its canonical form \textit{sifuri}).

\subsubsection{Levenshtein Baseline Comparison}
\label{subsubsec:levenshtein}

As a string-level baseline, a Levenshtein-distance approach was also evaluated, in which each greedy ASR hypothesis is mapped to the digit label in the domain vocabulary with the smallest edit distance, operating directly on character sequences without learned embeddings.

\subsubsection{Results and Analysis}
\label{subsubsec:domain-results}

Table~\ref{tab:ssdd_exploratory} summarises the performance of both domain-vocabulary matching strategies on the SSDD dataset, alongside the greedy baseline and KenLM decoding for comparison.

\begin{table}[!ht]
\centering
\small
\renewcommand{\arraystretch}{1.3}
\begin{tabularx}{\columnwidth}{|l|X|}
      \hline
      \textbf{Method} & \textbf{WER(\%)} \\ \hline
      Greedy (Baseline) & 73.77 \\ \hline
      KenLM Beam Search & 76.00 \\ \hline
      Semantic Mapping (MiniLM) & 44.37 \\ \hline
      \textbf{Levenshtein Distance} & \textbf{20.20} \\ \hline
\end{tabularx}
\caption{Domain-vocabulary matching results on the SSDD dataset.
The Levenshtein-distance baseline outperforms
the semantic embedding approach.}
\label{tab:ssdd_exploratory}
\end{table}

\begin{table}[!ht]
\centering
\small
\renewcommand{\arraystretch}{1.2}
\begin{tabularx}{\columnwidth}{|l|X|X|}
      \hline
      \textbf{Input} & \textbf{Greedy Output}  & \textbf{Mapped Output} \\ \hline
      sifuri (0) & \textit{shifuri}  & \textbf{sifuri} \\
      nane (8) & \textit{nany} & \textbf{nane} \\ \hline
\end{tabularx}
\caption{Selected examples of domain-vocabulary mapping on SSDD
where both approaches recover the intended digit from corrupted greedy outputs.
Despite such individual successes, semantic mapping achieves
a higher overall WER than Levenshtein matching (Table~\ref{tab:ssdd_exploratory}).}
\label{tab:mapping_examples}
\end{table}

Both approaches improve over the greedy baseline, confirming that domain-vocabulary matching provides a useful correction layer for isolated utterances. However, the Levenshtein-distance baseline outperforms semantic mapping by 24.17 percentage points (WER 20.20\% vs.\ 44.37\%).

\subsubsection{Limitation of Semantic Mapping}
\label{subsubsec:why-underperformed}

The performance gap between the two approaches highlights several limitations of the semantic embedding strategy in this particular setting:

\paragraph{Closed vocabulary.}
The SSDD task involves mapping to only ten digit labels (0--9).
In such a small, discrete label space, Levenshtein distance provides an effective matching baseline: even heavily corrupted outputs typically share more characters with the correct digit name than with any other candidate. Semantic embeddings, by contrast, introduce an additional layer of abstraction that offers limited benefit when the target set can be distinguished directly at the character level.

\paragraph{Semantic Proximity.} Swahili digit names (e.g., \textit{sifuri}, \textit{moja}, \textit{mbili}, \dots, \textit{tisa}) are semantically related---they all denote numbers and occupy a similar region in the embedding space. Since the SSDD vocabulary items lack meaningful semantic relationships to one another beyond their shared numerical category, there is no underlying structure for the embedding model to exploit.
As a result, embeddings of corrupted inputs may fall closer to the wrong digit than the correct one, whereas character-level edit distance is not affected by semantic category membership.

\paragraph{Noise Severity.}
While the multilingual embedding space is generally robust against minor orthographic errors---successfully mapping distortions such as \textit{shifuri} to \textit{sifuri} in individual cases---the overall accuracy on SSDD suggests that many corrupted outputs exceed this tolerance threshold. The compounding effects of background noise and the 8\,kHz bandwidth limitation (Section~\ref{challenges}) produce distortions that go beyond minor character-level variations, resulting in embeddings that do not reliably cluster near the correct digit label across the full dataset.

\paragraph{Bandwidth Mismatch.}
As discussed in Section~\ref{challenges}, the SSDD recordings were captured at 8\,kHz and upsampled to 16\,kHz, losing frequency content above 4\,kHz. This bandwidth mismatch particularly affects Swahili fricatives and sibilants (\textit{sh}, \textit{s}), producing systematically corrupted greedy outputs that compound the difficulty for downstream semantic matching.

\paragraph{Vocabulary size constraints.}
On a ten-item label space, character-level edit distance exhibits few candidate collisions. Whether embedding-based matching offers comparative advantages in larger domain vocabularies with higher collision rates remains an open empirical question.

\subsection{Parameter-Efficient Adaptation (LoRA)}
\label{subsec:lora}

While semantic mapping improved over greedy decoding on isolated utterances, it did not outperform the simpler Levenshtein baseline (Section~\ref{subsec:domain-matching}). We also explored a second, independent direction: adaptation at the model-parameter level rather than the decoding level. Full fine-tuning of the XLSR-53 Large model (317M parameters) requires substantial computational resources. To investigate whether the acoustic backbone can be efficiently adapted under limited compute budgets, Low-Rank Adaptation (LoRA) \citep{lora} was applied to a smaller base model.

\subsubsection{Setup and Configuration}
\label{subsubsec:lora-setup}

LoRA was applied to \texttt{facebook/wav2vec2-base} \citep{wav2vec2} (95M parameters), trained on the same validated Common Voice Swahili dataset used for the main experiments. The majority of the Transformer backbone was frozen, and rank-decomposition matrices were injected into
the query, key, value, and output projection layers of the multi-head attention modules. The experiment was conducted on a single NVIDIA T4 GPU. Table~\ref{tab:lora_config} summarises the configuration.

\begin{table}[H]
\centering
\begin{tabular}{l c}
\hline
\textbf{Parameter} & \textbf{Configuration} \\
\hline
Base Model & Wav2Vec 2.0 Base (95M) \\
LoRA Rank ($r$) & 32 \\
LoRA Alpha ($\alpha$) & 64 \\
Target Modules & q, v, k, out\_proj \\
LoRA Dropout & 0.05 \\
Trainable Parameters & 2.43\% ($\sim$2.3M) \\
Learning Rate & $1 \times 10^{-4}$ \\
Max Training Steps & 4,000 \\
\hline
\end{tabular}
\caption{LoRA experimental configuration for Wav2Vec 2.0 Base.}
\label{tab:lora_config}
\end{table}

Unlike standard PEFT approaches that may freeze the entire encoder
\citep{peft}, the linear projection head was explicitly unfrozen.
This is necessary to map the high-dimensional hidden states
to a Swahili character-level vocabulary,
which includes language-specific characters and the word delimiter.

\subsubsection{Results and Trade-offs}
\label{subsubsec:lora-results}

Table~\ref{tab:lora_comparison} compares the LoRA-adapted Base model
against the fully fine-tuned XLSR-53 Large model.

\begin{table}[H]
\centering
\renewcommand{\arraystretch}{1.3}
\begin{tabularx}{\columnwidth}{
>{\raggedright\arraybackslash}p{0.45\columnwidth} |
>{\centering\arraybackslash}p{0.2\columnwidth} |
>{\centering\arraybackslash}p{0.2\columnwidth}
}
\hline
\textbf{Metric} & \textbf{Full FT} & \textbf{LoRA} \\
\hline
Wav2Vec 2.0 Variant & XLSR-53 & Base \\
Total Parameters & 317M & 95M \\
Trainable Parameters & 100\% & 2.43\% \\
Training Steps & 13,512 & 4,000 \\
Validation Loss & 14.46\% & 52.36\% \\
Final WER & 24.53\% & 54.29\% \\
\hline
\end{tabularx}
\caption{Comparison of full fine-tuning (XLSR-53 Large)
and LoRA adaptation (Wav2Vec 2.0 Base).}
\label{tab:lora_comparison}
\end{table}

The LoRA-adapted model achieved a WER of 54.29\%,
substantially higher than the fully fine-tuned XLSR-53 benchmark (24.53\%).
Qualitative analysis revealed that the model successfully captured
basic phoneme-to-character mappings and produced outputs with
recognisable morphological structure, albeit with frequent
word boundary errors and minor spelling variations.

Several factors contribute to the performance gap, making it
difficult to isolate the effect of LoRA itself:

\begin{itemize}
    \item \textbf{Model capacity:} The Base model (95M parameters) has
    substantially less capacity than XLSR-53 Large (317M), and was
    pre-trained on fewer languages with less diverse acoustic data.

    \item \textbf{Training budget:} The LoRA experiment was limited
    to 4,000 steps on a single T4 GPU, compared to 13,512 steps
    for full fine-tuning.

    \item \textbf{Confounded comparison:} Because the LoRA experiment
    uses a different base architecture \textit{and} a different
    fine-tuning strategy, we cannot disentangle the contributions of
    model size, pre-training coverage, and parameter-efficient adaptation.
    Applying LoRA directly to XLSR-53 Large would provide a more controlled
    comparison, but was infeasible given our GPU constraints.
\end{itemize}

Despite these limitations, the result indicates that while parameter-efficient adaptation
on a smaller backbone reduces training overhead, it incurs a substantial performance penalty
(54.29\% vs.\ 24.53\% WER) under the evaluated compute budget.
Due to the confounding architectural and training differences, evaluating LoRA's standalone
efficacy independently of backbone size remains an objective for future controlled comparisons on the XLSR-53 architecture.

To examine whether KenLM decoding remains beneficial with a weaker acoustic model, we also evaluated the LoRA-adapted model on the Swahili Bible read-speech dataset (Table~\ref{tab:lora_tts}). KenLM beam search reduced the WER from 66.43\% to 44.52\%, a 33.0\% relative reduction, comparable to the 34.0\% obtained with the fully fine-tuned model (Table~\ref{tab:tts_results}). The CER decreased only from 16.34\% to 13.61\%, suggesting that the gain comes mainly from correcting the word boundary errors noted above rather than character-level errors. Even with KenLM, however, the LoRA model remains behind the fully fine-tuned model with greedy decoding (44.52\% vs.\ 31.79\%), indicating that the language model narrows but does not close the gap introduced by the weaker backbone.

\begin{table}[H]
\centering
\small
\renewcommand{\arraystretch}{1.3}
\begin{tabularx}{\columnwidth}{|l|X|X|}
      \hline
      \textbf{Method} & \textbf{WER(\%)} & \textbf{CER(\%)} \\ \hline
      Greedy (Baseline) & 66.43  & 16.34  \\ \hline
      \textbf{KenLM Beam Search} & \textbf{44.52} & \textbf{13.61}  \\ \hline
\end{tabularx}
\caption{Performance of the LoRA-adapted Wav2Vec 2.0 Base model on the continuous Swahili Bible read-speech dataset.}
\label{tab:lora_tts}
\end{table}

\section{Challenges and Limitations}
\label{challenges}
A limitation of our KenLM decoding evaluation is that the continuous speech corpus consists entirely of Bible readings, whereas the exact training text of the external KenLM is not fully documented by its original creators. Although our inspection of the model's n-grams indicates that it primarily captures newswire and general-domain written Kiswahili, a mild domain confound may persist due to the shared stylistic characteristics of formal written language. Consequently, a portion of the observed WER reduction may reflect the model's adaptation to formal Kiswahili grammar and syntax rather than a fully domain-independent linguistic prior. Future work will focus on evaluating this approach across a broader variety of spoken text domains, such as casual speech and conversational dialogue, to better assess its generalizability.

While semantic mapping improved over greedy decoding, it was clearly outperformed by simple Levenshtein matching, and its utility is restricted to closed-set domains such as the 0--9 digit vocabulary. Direct application to open-domain conversations would be difficult due to the vocabulary explosion and potential semantic overlap. To expand this methodology, a lightweight Named Entity Recognition (NER) module could be integrated to dynamically constrain the semantic search space.

Analysis of the SSDD results revealed a demographic performance gap, where female speakers exhibited a WER approximately 10.00\% higher than male speakers. Furthermore, the lack of speaker metadata prevented an analysis of regional dialectal variations. Given the sociolinguistic diversity among speakers of Swahili, balanced dataset collection will be essential to mitigate these systemic biases.

A further confound in the SSDD evaluation concerns the dataset's native sampling rate. SSDD was recorded at 8 kHz and later upsampled to 16 kHz to satisfy the model's input requirements. However, upsampling cannot recover frequency content above 4 kHz that was absent in the original recordings, and may introduce resampling artefacts in the process. This is particularly relevant for Swahili, where fricatives and sibilants (e.g., \textit{sh}, \textit{s}) carry substantial high-frequency information that the model was trained to use at 16 kHz. 
Consequently, the degraded performance observed on SSDD cannot be attributed solely to background noise. It conflates two distinct factors of acoustic noise and bandwidth mismatch between training and evaluation data. Crucially, this bandwidth limit bottlenecks the acoustic model's generation of greedy outputs (producing corrupted tokens like \textit{shifuri}), which consequently forces the vocabulary-matching step to restore the canonical form (\textit{sifuri}). Disentangling these relative contributions, for instance through controlled band-limiting experiments on the wideband read-speech corpus, remains future work.


The LoRA experiment was conducted on Wav2Vec 2.0 Base rather than the XLSR-53 because of the constraints on our GPU setup. 
As a consequence, the observed 54.29\% WER reflects both the effect of parameter-efficient adaptation and the reduced capacity of the smaller base model. 
We note that applying LoRA directly to the XLSR-53 model would give a more informative comparison, allowing us to evaluate the effect of LoRA independently of the model size. This comparison is left for future work.

\section{Further Directions}

Although our results demonstrate that fine-tuning a multilingual pre-trained model significantly improves Swahili ASR performance, several directions remain for future research. These can be divided into those related to the general ASR system and further investigations motivated by the exploratory experiments presented in Section~\ref{sec:exploratory}.

\subsection{Improving the Main ASR System}

Low-resource settings suffer primarily from limited training data. Future work could incorporate data augmentation techniques such as speed perturbation, pitch shifting, volume scaling, and background noise injection. These techniques artificially increase data diversity and help the model generalise to different speaking rates, accents, and recording conditions. 

Given the scarcity of labelled Swahili speech, future work could also leverage unlabelled audio using pseudo-labelling techniques. A strong ASR model (e.g., Whisper or a larger XLS-R variant) could generate pseudo-transcriptions for additional Swahili speech data. These pseudo-labelled samples could then be filtered and used to further fine-tune the model, potentially improving performance without additional manual annotation.

An alternative candidate for our Swahili ASR task is OpenAI's Whisper \citep{whisper}: a large-scale supervised model trained on approximately 680,000 hours of labelled audio collected from the web. Whisper employs an encoder-decoder Transformer architecture: the encoder encodes log-Mel spectrograms into contextual representations, and the decoder auto-regressively produces token sequences conditioned on them. 
Future work could compare the current approach with Whisper in order to determine which architecture is more suitable for ASR in low-resource languages. Exploring and implementing different model architectures will provide further insight into their effectiveness under limited data conditions.

\subsection{Future Directions Based on Exploratory Findings}
The second set of directions arises from the exploratory experiments presented in Section~\ref{sec:exploratory}. 

The results of the LoRA experiment cannot isolate the effect of parameter-efficient adaptation because the LoRA model used a smaller backbone than the fully fine-tuned benchmark. A more controlled comparison could therefore apply LoRA directly to the same XLSR-53 architecture used in Section~\ref{subsec:models}. Keeping architecture and training data fixed would allow the effect of parameter-efficient adaptation to be separated from the effects of model capacity and pre-training coverage.

The domain-vocabulary experiments also suggest several directions for future investigation. Although semantic embedding-based mapping improved substantially over greedy decoding, it remained inferior to Levenshtein matching on the ten-item SSDD vocabulary. Future work could investigate whether this relationship changes as the domain vocabulary becomes larger and more diverse. Evaluating approaches in domains that contain hundreds or thousands of possible terms would provide a stronger test of whether semantic representations offer an advantage when simple character-level matching becomes less discriminative.

Another possibility is to combine lexical and semantic matching rather than treating them as competing alternatives. For example, edit-distance similarity could provide character-level information for acoustically corrupted hypotheses, while semantic similarity could be used to resolve ambiguous lexical candidates. This kind of hybrid approach could potentially preserve the character-level matching reliability while benefiting from semantic information in cases where surface similarity is insufficient.

Overall, these questions could extend the findings of the present work in developing more targeted adaptation and decoding strategies for the specific challenges encountered in low-resource Swahili speech recognition.

\section{Conclusion}
This study investigated complementary decoding and adaptation strategies for low-resource Swahili automatic speech recognition. By evaluating speech across differing contextual and acoustic conditions, our results demonstrate that decoding constraints must be matched to the operational domain rather than applied uniformly. 

For continuous speech, integrating an n-gram linguistic prior via KenLM effectively resolved morphological word-boundary ambiguities inherent to Swahili, yielding a 34.0\% relative reduction in WER (31.79\% to 20.98\%). In isolated, context-free settings under severe acoustic degradation, external language modeling degraded performance, whereas vocabulary-level constraints provided critical error recovery. However, while dense semantic mapping with MiniLM reduced WER over greedy decoding (44.37\% vs.\ 73.77\%), surface-level Levenshtein matching achieved substantially lower WER (20.20\%). This highlights that in small, discrete label spaces, dense semantic representations offer limited utility over character-level distance due to semantic proximity among category members. Finally, our parameter-efficient adaptation experiments indicate that while LoRA reduces trainable parameters to 2.43\%, recognition remains constrained by the capacity of the smaller backbone, although KenLM decoding still yields a 33.0\% relative WER reduction.

Future work will investigate hybrid decoding mechanisms that combine lexical edit distances with continuous representations, scaling vocabulary constraints to larger, open-ended domains, and conducting controlled parameter-efficient evaluations directly on large multilingual backbones.

\section{Ethical Consideration}
Our work mainly relies on publicly available datasets which include Mozilla Common Voice, a Swahili Bible dataset, and a Spoken Swahili Digit Dataset. Although these resources allowed our low-resource research to be implemented, we did encounter certain biases. Common Voice is crowdsourced; features such as gender and accent are not evenly distributed. In our SSDD, we observed a performance gap between male and female speakers, suggesting a potential gender-related bias. The Swahili Bible dataset is domain-specific and contains religious content, which may bias the language model towards formal or scriptural linguistic patterns. As a result, the system may generalise less effectively to conversational or informal speech domains.

Training and fine-tuning large Transformer-based models, such as XLSR-53, requires non-trivial computational resources, large-scale multilingual pre-trained models incur substantial energy costs. To mitigate computational expense, we rely on publicly available pre-trained models and explore parameter-efficient fine-tuning strategies, such as LoRA. This approach reduces computational overhead and promotes more sustainable experimentation in low-resource research settings.

We acknowledge that advanced ASR technologies, particularly those developed for low-resource languages, carry inherent dual-use risks: unauthorised surveillance, profiling, or the generation of disinformation. Our primary motivation for this research is to empower Swahili-speaking communities by improving their access to digital technologies and supporting inclusive communication. We strongly advocate for the responsible deployment of these models, ensuring transparent data governance, privacy protections, and community engagement to prevent any use that could undermine human rights or societal well-being.

\section{Bibliographical References}\label{sec:reference}

\bibliographystyle{lrec2026-natbib}
\bibliography{asr-swahili-lrec2026}

\section{Language Resource References}
\label{lr:ref}
\bibliographystylelanguageresource{lrec2026-natbib}
\bibliographylanguageresource{languageresource}


\end{document}